\PassOptionsToPackage{sort&compress}{natbib}
\documentclass[]{navercloud}

\usepackage{times}
\usepackage[T1]{fontenc}
\usepackage{inconsolata}
\usepackage{amsmath}
\usepackage{amssymb}
\usepackage{arydshln}
\usepackage{pifont}
\usepackage{wrapfig}
\usepackage{needspace}

\setcitestyle{numbers,square}

\crefname{figure}{Fig.}{Figs.}
\Crefname{figure}{Figure}{Figures}
\crefname{table}{Tab.}{Tabs.}
\Crefname{table}{Table}{Tables}
\crefname{section}{Sec.}{Secs.}
\Crefname{section}{Section}{Sections}
\crefname{appendix}{Appendix}{Appendices}
\Crefname{appendix}{Appendix}{Appendices}
\crefname{equation}{Eq.}{Eqs.}
\Crefname{equation}{Equation}{Equations}

\DeclareMathOperator*{\argmin}{arg\,min}
\DeclareMathOperator*{\argmax}{arg\,max}
\newcommand{\Lrec}{\mathcal{L}_{\text{rec}}}
\newcommand{\sg}{\mathrm{sg}}
\newcommand{\cmark}{\textcolor[rgb]{0.13,0.55,0.13}{\ding{51}}}
\newcommand{\xmark}{\textcolor[rgb]{0.80,0.10,0.10}{\ding{55}}}

\newtheorem{proposition}{Proposition}

\makeatletter
\newcommand{\symfootnotetext}[2]{%
  \protected@xdef\@thefnmark{#1}%
  \@footnotetext{#2}%
}
\makeatother

\title{Pull-Push Vector Quantization:\\Learning Every Code without Auxiliary Losses}

\author[1,2\ddagger*]{Joowon Kim}
\author[2*]{Jung Hyun Lee}
\author[1,3]{Joonsuk Park}
\author[2,4\dagger]{Eunho Yang}
\author[1,2\dagger]{Jeonghoon Kim}

\affiliation{$^1$NAVER Cloud, $^2$KAIST, $^3$University of Richmond, $^4$AITRICS}

\abstract{
Autoregressive (AR) image generators represent images as sequences of discrete tokens produced by a vector-quantized (VQ) tokenizer.
Its nearest-code assignment passes no gradient to the codebook, so training requires auxiliary codebook and commitment losses that pull codes and encoder features toward each other.
However, these losses minimize a distance in the encoder space, not the reconstruction loss.
We find that the codebook loss gradient is poorly aligned with its reconstruction gradient, while the commitment loss gradient opposes it for most encoder features.
We propose Pull-Push Vector Quantization (PPVQ), which passes the reconstruction gradient to every code through a Gaussian kernel on its distance to the encoder feature.
The gradient pulls a code toward the encoder feature when selecting that code would lower the loss and pushes it away otherwise.
This pull-push gradient replaces the auxiliary losses, so PPVQ trains the whole tokenizer with the reconstruction loss alone and keeps every code in use.
On ImageNet $256\times256$, replacing only the quantizer of FVQ~\cite{fvq} and IBQ~\cite{shi2025ibq} with PPVQ lowers rFID at every codebook size we test, and class-conditional AR models trained on PPVQ tokens reach lower gFID.
When the tokenizer and the generator are trained jointly with GEAR~\cite{gear}, PPVQ lowers gFID by 18--30\% relative to IBQ.
Overall, PPVQ offers a way to train VQ tokenizers in which the reconstruction loss is the only training signal for every code.
}

\metadata[\optimisticfont Email]{\raggedright\email{kjwispro@kaist.ac.kr}, \email{onliwad101@kaist.ac.kr}, \email{park@joonsuk.org},\\ \email{eunhoy@kaist.ac.kr}, \email{jeonghoon.samuel@gmail.com}}

\begin{document}

\maketitle
\symfootnotetext{$*$}{Equal contribution. \quad $^{\dagger}$Corresponding authors. \quad $^{\ddagger}$Work done during an internship at NAVER Cloud.}

\section{Introduction}
\label{sec:intro}

\begin{figure}[t]
  \centering
  \includegraphics[width=1\linewidth]{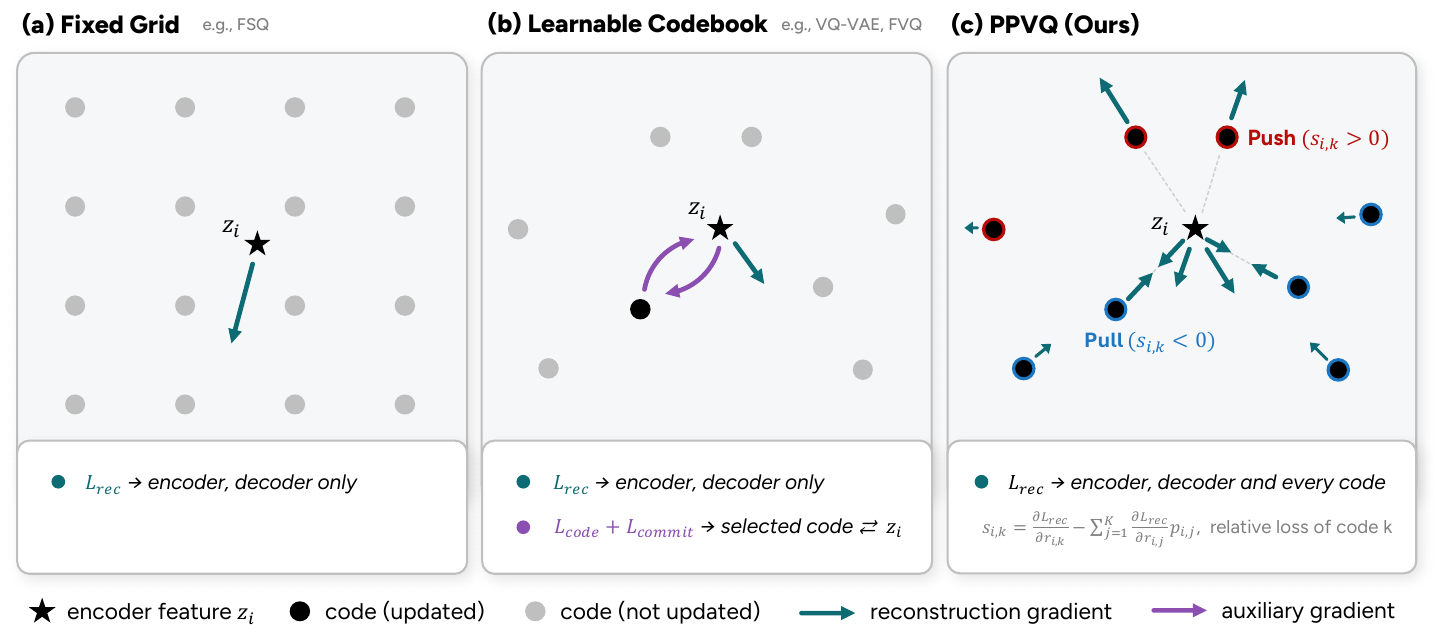}
  \caption{\textbf{Comparison of vector quantization methods.}
  (a) With a fixed grid, the codes are not trained, and the reconstruction loss trains only the encoder and decoder.
  (b) With a learnable codebook, the reconstruction loss trains only the encoder and decoder, and auxiliary losses update the selected code.
  (c) \textbf{PPVQ} trains the encoder, the decoder, and every code with the reconstruction loss alone. Loss-decreasing codes are pulled toward the encoder feature $z$, and loss-increasing codes are pushed away.}
  \label{fig:concept}
  \vspace{-1em}
\end{figure}

Autoregressive (AR) models have made remarkable progress in image generation by representing images as sequences of discrete tokens and generating them through next-token prediction~\cite{esser2021vqgan,sun2024llamagen,tian2024var}.
Recent unified multimodal models also use discrete visual tokens, which let a language model process and generate images through the same next-token prediction~\cite{chen2025janus,emu35}.
At the core of this approach is a vector-quantized (VQ) tokenizer, where an encoder maps image patches to feature vectors, and a vector quantizer replaces each feature vector with its nearest code in a learned codebook~\cite{van2017vqvae,esser2021vqgan}.
The codebook thus defines the visual vocabulary used by AR models, so the quality of the tokenizer is fundamental to generation performance.

A VQ tokenizer is trained to minimize reconstruction loss, where the decoder reconstructs the image from the codes selected from the codebook for the encoder features.
Since the nearest-code assignment is non-differentiable, most prior work relies on the straight-through estimator~\cite{bengio2013ste}, which copies gradients from the decoder input to the encoder output.
Notably, this approach allows the reconstruction loss to update the encoder and the decoder, but not the codebook.
Codebook learning therefore requires the auxiliary losses: the \textit{codebook loss} and the \textit{commitment loss} (\cref{fig:concept}b).
The codebook loss moves each selected code toward its assigned encoder features, while the commitment loss pulls each encoder feature toward its selected code.
By keeping encoder features and their corresponding codes close, these losses help the VQ tokenizer recover from low codebook utilization early in training.
Fixed-grid quantizers such as FSQ~\cite{mentzer2024fsq} need no auxiliary losses, but their codes cannot adapt to the data (\cref{fig:concept}a).
IBQ~\cite{shi2025ibq} passes the reconstruction gradient to every code through a softmax but still uses these auxiliary losses for codebook utilization.

In practice, however, these auxiliary losses are poorly aligned with reconstruction loss minimization and can even hinder it.
They minimize a distance in the encoder space, not the reconstruction loss.
To quantify this effect, we compare the gradients of these auxiliary losses with those of the reconstruction loss in each model we tested.
The codebook loss gradient has no consistent direction relative to the reconstruction gradient, with a mean cosine similarity close to zero (0.08--0.16), and the commitment loss gradient points against it for most encoder features.
Applying the codebook loss update to the codes raises the reconstruction loss on most images, and so does adding the commitment loss update to the encoder update.
These findings suggest that jointly minimizing auxiliary and reconstruction losses can lead to suboptimal VQ tokenizer training.
Simply removing these losses is not a solution either, because codebook utilization then remains low (19.8\% for IBQ, \cref{sec:noaux}).

To this end, we propose Pull-Push Vector Quantization (PPVQ), which jointly optimizes the encoder and codebook using the reconstruction loss alone, without auxiliary losses (\cref{fig:concept}c).
PPVQ computes Gaussian kernels between each encoder feature and all codes and selects the code with the highest kernel value.
By treating these kernel values as unnormalized probabilities and letting gradients flow through the normalized probability of the selected code, PPVQ passes the reconstruction gradient to the encoder and every code.
More importantly, this gradient establishes a pull-push relationship between encoder features and codes.
A code is pulled toward an encoder feature if selecting it yields a greater reduction in reconstruction loss than using the probability-weighted sum of all codes, and pushed away otherwise.
Each encoder feature is updated in the direction opposite to the sum of the pull-push updates of all codes.

To isolate the effect of the quantizer, we apply PPVQ to FVQ~\cite{fvq} and IBQ~\cite{shi2025ibq}, recent VQ tokenizers with strong performance and high codebook utilization, and change only the assignment rule and the losses.
We then train class-conditional AR models on each tokenizer with the same recipe on ImageNet at $256\times256$.
PPVQ lowers rFID on both backbones without any auxiliary loss while keeping every code in use, and on the FVQ backbone it does so with both 16K and 262K codes.
AR models trained on PPVQ tokens also reach lower gFID, from 2.958 to 2.825 with the FVQ tokenizer and from 2.563 to 2.488 with IBQ.
Recent work trains the tokenizer and the generator end to end, so that the tokenizer's latents become easier for the generator to learn~\cite{leng2025repae,chu2026e2e,gear}.
When we apply PPVQ in this setting with GEAR~\cite{gear}, gFID is 18--30\% lower than with the IBQ tokenizer.

Our contributions are as follows.
\begin{itemize}
  \setlength{\itemsep}{3pt}\setlength{\parskip}{0pt}\setlength{\topsep}{0pt}
  \item We propose PPVQ, which trains the codebook on the reconstruction loss without per-code auxiliary losses by sending the reconstruction gradient to every code. We derive its pull-push gradient in closed form.
  \item We show that the codebook loss gradient is poorly aligned with the reconstruction gradient and that the commitment loss gradient opposes it, so both auxiliary losses work against the reconstruction loss.
  \item On ImageNet $256\times256$, PPVQ improves both reconstruction and generation quality over the FVQ and IBQ tokenizers, and the improvement in generation quality is larger when the tokenizer and the AR generator are trained end to end.
\end{itemize}

\section{Background and Motivation}
\label{sec:motivation}

\subsection{Preliminaries: Vector Quantization}
\label{sec:prelim}

Let $E$ and $D$ be the encoder and decoder, and let $\mathcal{C}=\{\mathcal{C}_k\}_{k=1}^{K}$ denote the codebook.
Given an image $x$, the encoder produces $N$ feature vectors $z = \{z_i\}_{i=1}^{N}$, where $z_i\in\mathbb{R}^d$. Each feature vector is then quantized to its nearest code $\mathcal{C}_{k_i}\in\mathbb{R}^d$,
\begin{equation}
  k_i=\argmin_k \lVert z_i - \mathcal{C}_k \rVert_2, \qquad z_{q,i}=\mathcal{C}_{k_i}.
  \label{eq:assign}
\end{equation}
The decoder reconstructs the image from $z_q = \{z_{q,i}\}_{i=1}^{N}$.
Since the $\argmin$ operator is non-differentiable, the straight-through estimator~\cite{bengio2013ste} sets the decoder input to $\hat z=\{\hat z_i\}_{i=1}^{N}$ with $\hat z_i = z_i + \sg[z_{q,i}-z_i]$, where $\sg[\cdot]$ denotes the stop-gradient operation.
The forward pass then uses $z_{q,i}$, and the backward pass copies the gradient at the decoder input to $z_i$.
The reconstruction loss $\Lrec(x, D(\hat z))$ therefore updates $E$ and $D$ but not $\mathcal{C}$, leaving the codes without a direct training signal.

To address this issue, auxiliary losses are introduced to give the codebook a training signal and to keep the encoder features close to their codes~\cite{van2017vqvae}.
The \textit{codebook loss} $\mathcal{L}_{\mathrm{codebook}}=\lVert \sg[z]-z_q\rVert^2$ moves each selected code toward its assigned encoder features.
Meanwhile, the \textit{commitment loss} $\mathcal{L}_{\mathrm{commit}}=\lVert z-\sg[z_q]\rVert^2$ pulls each encoder feature toward its selected code.
The training objective is
\begin{equation}
  \min_{E,\,\mathcal{C},\,D}\;
  \underbrace{\Lrec\big(x, D(\hat z)\big)}_{E,\,D}
  + \underbrace{\lVert \sg[z] - z_q \rVert^2}_{\mathcal{C}}
  + \underbrace{\beta \lVert z - \sg[z_q] \rVert^2}_{E},
  \label{eq:vq}
\end{equation}
where the annotation under each term shows which parameters receive its gradients.

Since the codebook $\mathcal{C}$ is optimized through the codebook loss, not jointly with $E$ through the reconstruction loss, each code is pulled toward its assigned encoder features whether or not this move lowers the reconstruction loss.
Consequently, the learned codebook may be suboptimal for reconstruction.
For VQ, FVQ~\cite{fvq}, and IBQ~\cite{shi2025ibq}, we compare the auxiliary loss gradients with the corresponding reconstruction gradients (\cref{sec:obs_direction}) and evaluate how updates driven solely by each auxiliary loss affect the reconstruction loss (\cref{sec:obs_loss}).

\subsection{Gradient Misalignment of Auxiliary Losses}
\label{sec:obs_direction}

The codebook loss gradient $G_k^{\mathrm{code}}$ and the commitment loss gradient $g_i^{\mathrm{commit}}$ are
\begin{equation}
  \begin{aligned}
    G_k^{\mathrm{code}} &= \frac{\partial \mathcal{L}_{\mathrm{codebook}}}{\partial \mathcal{C}_k} \propto \sum_{i:\,k_i=k}(\mathcal{C}_k - z_i), \\
    g_i^{\mathrm{commit}} &= \beta\,\frac{\partial \mathcal{L}_{\mathrm{commit}}}{\partial z_i} = 2\beta\,(z_i - \mathcal{C}_{k_i}),
  \end{aligned}
  \label{eq:q1_aux}
\end{equation}
so a step along $-G_k^{\mathrm{code}}$ moves each selected code toward the mean of its assigned encoder features.
Let $g_i^{\mathrm{rec}}=\partial\Lrec/\partial z_{q,i}$ denote the reconstruction gradient with respect to the decoder input of encoder feature $i$.
The straight-through estimator passes this gradient directly to $z_i$, while preventing it from reaching the codebook (\cref{sec:prelim}).
Since the decoder inputs are the selected codes, we can estimate how each code affects the reconstruction loss by summing $g_i^{\mathrm{rec}}$ over its assigned encoder features. We define this sum as the reconstruction-gradient proxy of code $\mathcal{C}_k$,
\begin{equation}
  G_k^{\mathrm{rec}} := \sum_{i:\,k_i=k} g_i^{\mathrm{rec}} = \sum_{i:\,k_i=k} \frac{\partial\Lrec}{\partial z_{q,i}},
  \label{eq:q1_ref}
\end{equation}
which is exact under fixed assignments but never reaches the codebook in training.

\begin{wrapfigure}[16]{r}{0.5\textwidth}
  \centering
  \includegraphics[width=\linewidth]{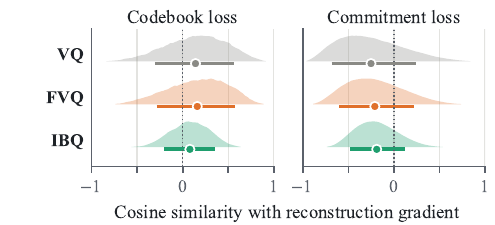}
  \caption{\textbf{Cosine similarities between the auxiliary gradients and the reconstruction gradients.} Dots show the mean and bars the 10th to 90th percentiles. VQ denotes the LlamaGen tokenizer (VQ-16)~\cite{sun2024llamagen}. FVQ applies a shared projector to update all codes, and IBQ propagates gradients to all codes through a dot-product-based softmax and adds an entropy penalty.}
  \label{fig:q1_dir}
\end{wrapfigure}

The auxiliary losses minimize distances in the encoder space, whereas the reconstruction loss measures the image error after decoding, so their gradients need not lower the reconstruction loss.
To quantify this misalignment, we measure $\cos(G_k^{\mathrm{code}},G_k^{\mathrm{rec}})$ for each selected code and $\cos(g_i^{\mathrm{commit}},g_i^{\mathrm{rec}})$ for each encoder feature (\cref{fig:q1_dir}), using 1{,}000 ImageNet training images at several training checkpoints for each method.

\Needspace{15\baselineskip}

For the codebook loss, the mean cosine similarity over codes is close to zero (0.08--0.16) across the three models with narrow 90\% bootstrap confidence intervals.
Moving codes toward their assigned encoder features is therefore poorly aligned with lowering the reconstruction loss.
For the commitment loss, the mean cosine similarities computed for an image are predominantly negative across all three models (one-sided sign test, $p<0.001$), so its updates tend to oppose the reconstruction gradient.
Together, these findings suggest that the auxiliary losses are poorly aligned with the reconstruction objective and can even conflict with it.
Both tests are detailed in the appendix.

\WFclear
\vspace{2\baselineskip}
\subsection{Auxiliary Loss Updates Hinder Reconstruction}
\label{sec:obs_loss}

The cosine similarities in \cref{sec:obs_direction} compare directions only.
We therefore also measure how each auxiliary loss update changes the reconstruction loss itself, in isolation from the other gradients and on the same images and checkpoints.

For the codebook, we compute the codebook loss gradients $G^{\mathrm{code}}=\{G_k^{\mathrm{code}}\}_{k=1}^K$ and then update the codebook $\mathcal{C}$ by a step of size $\lambda$ along $-G^{\mathrm{code}}$, keeping the encoder and decoder fixed.
To quantify how frequently this update increases reconstruction loss, we measure the percentage of images for which it increases,
\begin{equation}
  R_{\mathrm{codebook}} = \Pr\big[\,\Lrec(\mathcal{C} - \lambda\,G^{\mathrm{code}}) - \Lrec(\mathcal{C}) > 0\,\big] \times 100\% .
  \label{eq:r_code}
\end{equation}

For the encoder, we examine whether the commitment loss update interferes with reconstruction loss minimization.
We compare two updates of the encoder features $z$ with the same step size $\lambda$, one along the reconstruction gradients $g^{\mathrm{rec}}=\{g_i^{\mathrm{rec}}\}_{i=1}^{N}$ alone and one that also adds the commitment loss gradients $g^{\mathrm{commit}}=\{g_i^{\mathrm{commit}}\}_{i=1}^{N}$.
Since encoder features affect reconstruction through their selected codes, the updated encoder features are reassigned to their nearest codes.
We measure the percentage of images for which adding the commitment loss gradients gives a higher reconstruction loss,
\begin{equation}
  \begin{aligned}
    \Delta\Lrec &= \Lrec\big(z - \lambda(g^{\mathrm{rec}}+g^{\mathrm{commit}})\big) - \Lrec\big(z - \lambda\,g^{\mathrm{rec}}\big), \\
    R_{\mathrm{encoder}} &= \Pr\big[\,\Delta\Lrec > 0\,\big] \times 100\% .
  \end{aligned}
  \label{eq:r_enc}
\end{equation}

\Needspace{14\baselineskip}
\begin{wrapfigure}{r}{0.48\textwidth}
  \centering
  \vspace{-1em}
  \includegraphics[width=\linewidth]{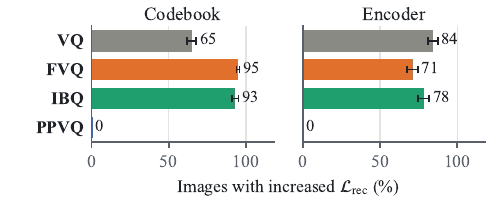}
  \caption{\textbf{Effects of the auxiliary losses on the reconstruction loss.}
  Percentage of images whose reconstruction loss increases when the codes move along the codebook loss gradient (left, $R_{\mathrm{codebook}}$) and when the commitment loss gradient is added to the encoder update (right, $R_{\mathrm{encoder}}$). PPVQ has no auxiliary losses, so both values are 0. Error bars are 95\% bootstrap confidence intervals over images from several training checkpoints.}
  \label{fig:q1_loss}
\end{wrapfigure}

As shown in \cref{fig:q1_loss} (left), codebook loss updates increase the reconstruction loss for the majority of images.
In VQ and FVQ, the codes receive no reconstruction gradients, so the codebook is trained entirely by auxiliary losses.
In contrast, updating the codes along the negative reconstruction gradients $-G^{\mathrm{rec}}$, where $G^{\mathrm{rec}}=\{G_k^{\mathrm{rec}}\}_{k=1}^K$, reduces the reconstruction loss for 94--99\% of images.

On the encoder side, incorporating the commitment-loss gradients results in a higher reconstruction loss than using the reconstruction gradients alone for 71--84\% of images (\cref{fig:q1_loss}, right).
Together, these results demonstrate that auxiliary-loss updates frequently hinder reconstruction loss minimization, either by increasing the reconstruction loss through codebook updates or by reducing the improvement from encoder updates.
The misalignment observed in \cref{sec:obs_direction} thus carries over to the reconstruction loss itself.

\section{Method}
\label{sec:method}

\Cref{sec:motivation} shows that the auxiliary losses used for codebook learning are poorly aligned with the reconstruction loss.
Nevertheless, existing VQ tokenizers rely on these losses to keep encoder features and their corresponding codes close, thereby helping overcome initially low codebook utilization.
We propose Pull-Push Vector Quantization (PPVQ), which removes these losses and lets the reconstruction loss itself bring encoder features and codes together (\cref{fig:concept}c).

\subsection{Pull-Push Vector Quantization (PPVQ)}
\label{sec:ppvq}

PPVQ computes Gaussian kernels between each encoder feature $z_i$ and all codes $\{\mathcal{C}_k\}_{k=1}^{K}$ and normalizes the kernel values to obtain the probability of assigning $z_i$ to each code $\mathcal{C}_k$,
\begin{equation}
  p_{i,k} = \frac{\exp\!\big(-\tfrac{\tau}{2}\lVert z_i - \mathcal{C}_k \rVert^2\big)}{\sum_{j=1}^{K}\exp\!\big(-\tfrac{\tau}{2}\lVert z_i - \mathcal{C}_j \rVert^2\big)}, \qquad p_i = \{p_{i,k}\}_{k=1}^K \label{eq:posterior}
\end{equation}
where $p_i \in [0, 1]^K$ and $\tau>0$ controls the sharpness of the assignment distribution.
In the forward pass, PPVQ selects the code with the highest assignment probability,
\begin{equation}
  r_i = \mathrm{OneHot}\big(\argmax_{k} p_{i,k}\big), \qquad z_{q, i} = r_i^\top \mathcal{C},
  \label{eq:forward}
\end{equation}
where $r_i = \{r_{i, k}\}_{k=1}^K \in \{0,1\}^K$ is a one-hot vector indicating the selected code.
Since $p_{i,k}$ increases as the distance between $z_i$ and $\mathcal{C}_k$ decreases, PPVQ selects the nearest code $\mathcal{C}_{k_i}$, as in standard VQ (\cref{sec:prelim}), so that $r_{i,k_i}=1$ and $r_{i,k}=0$ for all $k \neq k_i$.

In the backward pass, the $\argmax$ and $\mathrm{OneHot}$ operators are non-differentiable, preventing gradients from propagating from $r_{i}$ to $p_{i}$.
To enable gradient-based optimization, we apply a straight-through estimator from $r_i$ to $p_i$, which copies the gradient with respect to each $r_{i,k}$ to $p_{i,k}$,\begin{align}
  \frac{\partial \Lrec}{\partial p_{i,k}} = \frac{\partial \Lrec}{\partial r_{i,k}}, \qquad k = 1, \dots, K.\label{eq:ste}
\end{align}
The assignment probabilities $p_i$ are differentiable functions of the encoder feature $z_i$ and all codes $\{\mathcal{C}_k\}_{k=1}^{K}$ in the forward pass, and \cref{eq:ste} provides their gradients from those of the one-hot assignments $r_{i,k}$ in the backward pass.
The reconstruction gradient thus propagates to both the encoder and the entire codebook.
Unlike the conventional VQ objective in \cref{eq:vq}, PPVQ requires neither the codebook loss nor the commitment loss.
It also does not require the entropy loss that some tokenizers introduce to improve codebook utilization~\cite{shi2025ibq}.
Consequently, PPVQ jointly optimizes the encoder, the codebook, and the decoder using the reconstruction loss alone, without any auxiliary losses:
\begin{align}
  \min_{E,\,\mathcal{C},\,D}\; \underbrace{\Lrec\big(x, D(z_q)\big)}_{E,\,\mathcal{C},\,D}.
  \label{eq:ppvq_loss}
\end{align}

\subsection{Reconstruction-Driven Pull-Push Dynamics}
\label{sec:pullpush}

PPVQ not only enables reconstruction-driven codebook learning but also encourages encoder features and codes to form clusters that minimize reconstruction loss. We theoretically show that PPVQ induces pull-push dynamics between encoder features and codes, in which each code is pulled toward or pushed away from an encoder feature according to its contribution to reconstruction loss minimization. In turn, each encoder feature is updated through the combined attractive and repulsive contributions of all codes. The following proposition formalizes these dynamics.

\begin{proposition}\label{prop1}
    Consider a single encoder feature $z_i$ and a codebook $\mathcal{C}=\{\mathcal{C}_k\}_{k=1}^{K}$. For each $k=1,\ldots,K$,
    \begin{align}
    \frac{\partial \Lrec}{\partial \mathcal{C}_k} = &r_{i,k} \frac{\partial \Lrec}{\partial z_{q,i}} + \nonumber \\
    &\tau p_{i,k}
    \underbrace{
    \left(
     \frac{\partial \Lrec}{\partial r_{i,k}}
     - \sum_{j=1}^K \frac{\partial \Lrec}{\partial r_{i,j}}p_{i,j}
    \right)
    }_{s_{i,k} \in \mathbb{R}}(z_i-\mathcal{C}_k), \label{eq:prop1}
    \end{align}
    and
    \begin{align}
    \frac{\partial \Lrec}{\partial z_i} = -\tau\sum_{k=1}^K p_{i,k}s_{i,k}(z_i-\mathcal{C}_k).
    \end{align}
\end{proposition}

In Proposition~\ref{prop1}, $s_{i,k}$ measures the difference between the sensitivity of the reconstruction loss to code $\mathcal{C}_k$ and the probability-weighted average sensitivity across all codes.
Since $\tau>0$ and $p_{i,k}>0$, the sign of $s_{i,k}$ affects the direction of each code's update.
Codes with $s_{i,k}<0$ are pulled toward $z_i$, as they are more favorable for reconstruction than the probability-weighted average, whereas those with $s_{i,k}>0$ are pushed away.
Conversely, the encoder feature $z_i$ is attracted toward codes with $s_{i,k}<0$ and repelled from those with $s_{i,k}>0$.
These dynamics motivate the name ``Pull-Push Vector Quantization'' (PPVQ).

We compare the codebook updates of conventional VQ and PPVQ.
Let $V_k$ denote the set of encoder features assigned to code $\mathcal{C}_k$.
The update directions $\Delta \mathcal{C}_k$ are
\begin{align}
\text{VQ:}\quad
&\Delta \mathcal{C}_k \propto \sum_{i\in V_k}(z_i-\mathcal{C}_k),\nonumber\\
\text{PPVQ:}\quad
&\Delta \mathcal{C}_k \propto -\sum_{i\in V_k}\frac{\partial \Lrec}{\partial z_{q,i}} + \sum_{i=1}^N \tau p_{i,k}s_{i,k}(\mathcal{C}_k-z_i).\nonumber
\end{align}
With the assignments fixed, the codebook loss in conventional VQ forces every code to move toward the mean of its assigned encoder features, whether or not this movement reduces reconstruction loss.
In contrast, PPVQ pulls each code toward or pushes it away from individual encoder features according to the sign of the corresponding $s_{i,k}$. Thus, PPVQ updates the codebook based on reconstruction loss minimization rather than merely minimizing the distances between encoder features and their assigned codes.

More importantly, these reconstruction-driven pull-push dynamics provide a mechanism for improving codebook utilization without auxiliary losses. In conventional VQ, an unused code ($V_k=\emptyset$) receives no gradient from the codebook loss, preventing this loss from directly updating the code to encourage its use. In PPVQ, however, \cref{eq:prop1} is aggregated over all encoder features, so even unused codes receive reconstruction gradients and can be pulled toward encoder features when doing so is favorable for reconstruction. We hypothesize that these dynamics help mitigate codebook collapse and encourage more balanced codebook utilization, which we investigate empirically in \cref{sec:geometry}.

\section{Experiments}
\label{sec:experiments}

We apply PPVQ to FVQ~\cite{fvq} and IBQ~\cite{shi2025ibq} and evaluate it on ImageNet~\cite{deng2009imagenet} at $256\times256$.
We compare reconstruction quality and codebook usage (\cref{sec:recon}), the generation quality of class-conditional AR models trained on each tokenizer (\cref{sec:gen}), and joint training of the tokenizer and the AR generator with GEAR~\cite{gear} (\cref{sec:joint}).

\paragraph{Setup.}
All tokenizers use $16\times$ downsampling (256 tokens per image) and code dimension 256.
In the training recipes of FVQ and IBQ, we replace only the assignment rule and the quantizer losses with PPVQ (\cref{eq:ppvq_loss}), and call the resulting tokenizers PPVQ-FVQ and PPVQ-IBQ, respectively.
As in standard VQ tokenizers~\cite{esser2021vqgan}, we use the perceptual (LPIPS~\cite{zhang2018lpips}) loss and the adversarial (GAN) loss of each recipe together with reconstruction loss.
We train 40 epochs with batch size 128 on the FVQ backbone and 330 epochs with batch size 256 on the IBQ backbone.
The default codebook size is 16K, and on the FVQ backbone we also train 262K codes.
PPVQ L2-normalizes $z$ and every code and uses $\tau=1$.
We report reconstruction FID (rFID) and codebook usage on the 50K ImageNet validation images.

For image generation, we train the AR models FVQ-L (300 epochs, batch size 1024) and IBQ-L (350 epochs, batch size 768) on the 16K baseline and PPVQ tokenizers of each backbone.
We evaluate 50K samples with the ADM evaluator~\cite{dhariwal2021adm} and report generation FID (gFID), spatial FID (sFID), Inception Score, precision, and recall.
Joint training follows GEAR~\cite{gear} and changes only the quantizer, from IBQ to PPVQ-IBQ.
Training details are in the appendix.

\begin{table}[t]
  \centering
  \caption{\textbf{Reconstruction on ImageNet $256\times256$.} rFID and codebook usage on the 50K validation images. The better rFID of each baseline and its PPVQ variant is in bold. \emph{Learnable codebook}: the codes themselves are learned. \emph{No auxiliary loss}: the quantizer is trained without codebook, commitment, or entropy losses. $^\dagger$Codebook size set to approximately match the default codebook size.}
  \label{tab:recon}
  \setlength{\tabcolsep}{7pt}
  \resizebox{0.8\linewidth}{!}{%
  \begin{tabular}{lcccccc}
    \toprule
    Method & \begin{tabular}[c]{@{}c@{}}Codebook\\size\end{tabular} & \begin{tabular}[c]{@{}c@{}}Code\\dimension\end{tabular} & \begin{tabular}[c]{@{}c@{}}Codebook\\usage $\uparrow$\end{tabular} & \begin{tabular}[c]{@{}c@{}}Learnable\\codebook\end{tabular} & \begin{tabular}[c]{@{}c@{}}No auxiliary\\loss\end{tabular} & rFID $\downarrow$ \\
    \midrule
    VQGAN~\cite{esser2021vqgan} & 16,384 & 256 & -- & \cmark & \xmark & 4.98 \\
    LlamaGen~\cite{sun2024llamagen} & 16,384 & 8 & 97\% & \cmark & \xmark & 2.19 \\
    Open-MAGVIT2~\cite{luo2024openmagvit2} & 16,384 & 14 & 100\% & \xmark & \xmark & 1.58 \\
    FSQ$^\dagger$~\cite{mentzer2024fsq} & 15,360 & 5 & 100\% & \xmark & \cmark & 2.625 \\
    FSQ$^\dagger$~\cite{mentzer2024fsq} & 262,144 & 6 & 99.3\% & \xmark & \cmark & 1.904 \\
    \midrule
    IBQ~\cite{shi2025ibq} & 16,384 & 256 & 96\% & \cmark & \xmark & 1.374 \\
    PPVQ-IBQ & 16,384 & 256 & 100\% & \cmark & \cmark & \textbf{1.341} \\
    \midrule
    FVQ~\cite{fvq} & 16,384 & 256 & 100\% & \cmark & \xmark & 1.306 \\
    PPVQ-FVQ & 16,384 & 256 & 100\% & \cmark & \cmark & \textbf{1.269} \\
    \noalign{\vskip 1pt}\cdashline{1-7}[0.6pt/1.5pt]\noalign{\vskip 2pt}
    FVQ~\cite{fvq} & 262,144 & 256 & 100\% & \cmark & \xmark & 1.013 \\
    PPVQ-FVQ & 262,144 & 256 & 100\% & \cmark & \cmark & \textbf{0.983} \\
    \bottomrule
  \end{tabular}}
\end{table}

\Needspace{15\baselineskip}
\subsection{Image Reconstruction}
\label{sec:recon}

\begin{wraptable}[12]{r}{0.40\textwidth}
  \centering
  \vspace{-4em}
  \caption{\textbf{Zero-shot reconstruction on CelebA-HQ $256\times256$.} Tokenizers trained on ImageNet are applied without fine-tuning. Codebook usage is measured on CelebA-HQ.}
  \label{tab:celeba}
  \resizebox{\linewidth}{!}{%
  \begin{tabular}{lrcc}
    \toprule
    Method & \begin{tabular}[c]{@{}c@{}}Codebook\\size\end{tabular} & \begin{tabular}[c]{@{}c@{}}Codebook\\usage $\uparrow$\end{tabular} & rFID $\downarrow$ \\
    \midrule
    IBQ~\cite{shi2025ibq} & 16,384 & 95.5\% & 4.225 \\
    PPVQ-IBQ & 16,384 &\textbf{ 100\%} & \textbf{4.058} \\
    \midrule
    FVQ~\cite{fvq} & 16,384 & 100\% & 4.561 \\
    PPVQ-FVQ & 16,384 & 100\% & \textbf{4.506} \\
    \noalign{\vskip 1pt}\cdashline{1-4}[0.6pt/1.5pt]\noalign{\vskip 2pt}
    FVQ~\cite{fvq} & 262,144 & 78.9\% & 3.978 \\
    PPVQ-FVQ & 262,144 & \textbf{90.1\%} & \textbf{3.878} \\
    \bottomrule
    \vspace{-5em}
  \end{tabular}}
\end{wraptable}

PPVQ lowers rFID on both backbones and uses every code in all three settings (\cref{tab:recon}).
On the FVQ backbone, rFID drops from 1.306 to 1.269 with 16K codes and from 1.013 to 0.983 with 262K codes, and on the IBQ backbone it drops from 1.374 to 1.341.
Among the quantizers in \cref{tab:recon}, only PPVQ learns its codebook without auxiliary losses. FSQ~\cite{mentzer2024fsq} also needs none, but its codebook is a fixed grid.
\Cref{fig:qual}a compares reconstructions on the FVQ backbone.
We often found that FVQ breaks fine textures, while PPVQ-FVQ preserves them better.
PPVQ also lowers rFID in all settings on CelebA-HQ~\cite{karras2018progressive} at $256\times256$, where the ImageNet tokenizers are evaluated without fine-tuning (\cref{tab:celeba}).

\subsection{Class-conditional Image Generation}
\label{sec:gen}

\begin{figure}[t]
  \centering
  \includegraphics[width=0.9\linewidth]{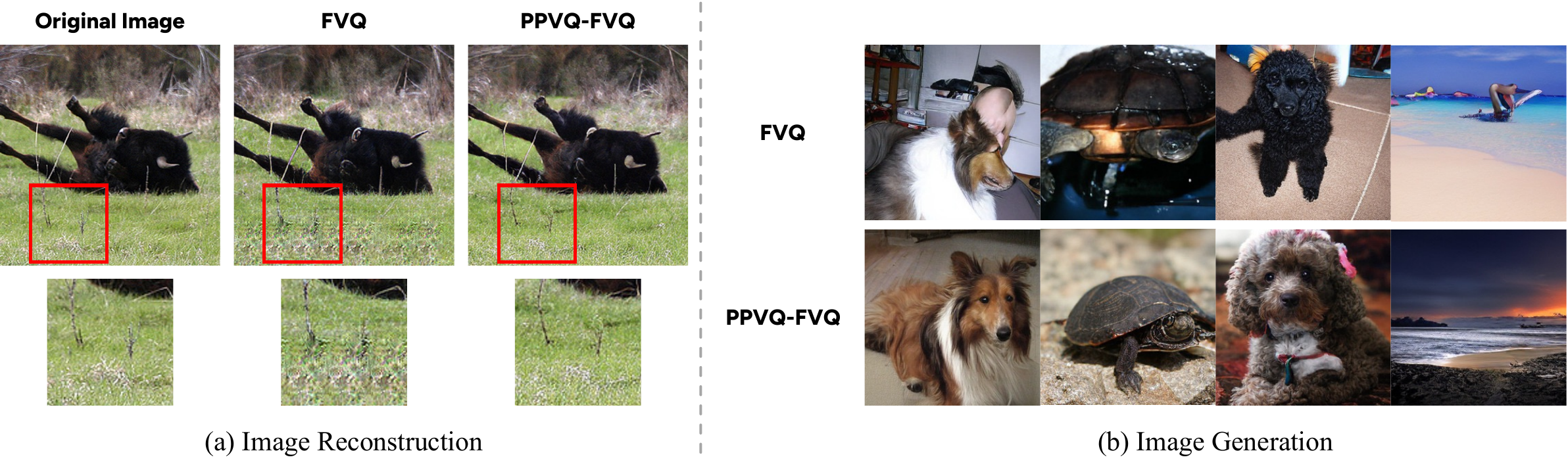}
  \caption{\textbf{Qualitative results} on ImageNet $256\times256$. (a)~Reconstructions by FVQ and PPVQ-FVQ. (b)~Class-conditional samples from AR models trained on FVQ tokens and on PPVQ-FVQ tokens.}
  \label{fig:qual}
\end{figure}

AR models trained on PPVQ tokens outperform models trained on the baseline tokens in gFID and sFID on both backbones (\cref{tab:gen}).
With FVQ-L, gFID drops from 2.958 to 2.825 and sFID from 6.462 to 6.278, and with IBQ-L, gFID drops from 2.563 to 2.488.
\Cref{fig:qual}b shows samples from the models trained on FVQ and PPVQ-FVQ tokens.

\begin{table}[h]
  \centering
  \caption{\textbf{Class-conditional generation on ImageNet $256\times256$.} Evaluated on 50K samples with the ADM evaluator. On each backbone, the better of the baseline and PPVQ tokenizers in gFID, sFID, and IS is in bold. The bottom rows are AR models trained on each tokenizer with the same recipe on two backbones, and the other rows are reported values. -- marks values that the original paper does not report.}
  \label{tab:gen}
  \resizebox{0.82\linewidth}{!}{%
  \begin{tabular}{llrccccc}
    \toprule
    Generator & Tokenizer & Parameters & gFID $\downarrow$ & sFID $\downarrow$ & IS $\uparrow$ & Precision $\uparrow$ & Recall $\uparrow$ \\
    \midrule
    MaskGIT~\cite{chang2022maskgit} & VQGAN & 227M & 6.18 & -- & 182.1 & 0.80 & 0.51 \\
    LDM-4~\cite{rombach2022ldm} & VAE & 400M & 3.60 & -- & 247.7 & -- & -- \\
    LlamaGen-L~\cite{sun2024llamagen} & LlamaGen VQ & 343M & 3.80 & -- & 248.3 & 0.83 & 0.51 \\
    LlamaGen-XL~\cite{sun2024llamagen} & LlamaGen VQ & 775M & 3.39 & -- & 227.1 & 0.81 & 0.54 \\
    Open-MAGVIT2-B~\cite{luo2024openmagvit2} & LFQ & 343M & 3.08 & -- & 258.3 & 0.85 & 0.51 \\
    Open-MAGVIT2-L~\cite{luo2024openmagvit2} & LFQ & 804M & 2.51 & -- & 271.7 & 0.84 & 0.54 \\
    VAR-d16~\cite{tian2024var} & multi-scale VQ & 310M & 3.30 & -- & 274.4 & 0.84 & 0.51 \\
    \midrule
    FVQ-L & FVQ & 343M & 2.958 & 6.462 & \textbf{279.9} & 0.846 & 0.533 \\
    FVQ-L & PPVQ & 343M & \textbf{2.825} & \textbf{6.278} & 276.7 & 0.843 & 0.538 \\
    \midrule
    IBQ-L & IBQ & 649M & 2.563 & 4.764 & 258.5 & 0.838 & 0.549 \\
    IBQ-L & PPVQ & 649M & \textbf{2.488} & \textbf{4.755} & \textbf{260.9} & 0.834 & 0.553 \\
    \bottomrule
  \end{tabular}}
\end{table}

\Needspace{20\baselineskip}
\subsection{Joint Tokenizer-Generator Training}
\label{sec:joint}

\begin{wraptable}[17]{r}{0.50\textwidth}
  \centering
  \vspace{-1.5em}
  \caption{\textbf{Joint tokenizer-generator training with GEAR.} All runs use the same IBQ-based GEAR architecture and differ only in the assignment rule. Top: GEAR-L. The first row trains the generator on a fixed PPVQ tokenizer with the same generator budget. Bottom: stage 1 for the other two generator sizes.}
  \label{tab:gear}
  \setlength{\tabcolsep}{3.5pt}
  \resizebox{1.0\linewidth}{!}{%
  \begin{tabular}{ccccccc}
    \toprule
    Model & Params & \begin{tabular}[c]{@{}c@{}}Setting\\(Training steps)\end{tabular} & Tokenizer & \begin{tabular}[c]{@{}c@{}}gFID $\downarrow$\\(w/o CFG)\end{tabular} & \begin{tabular}[c]{@{}c@{}}gFID $\downarrow$\\(w/ CFG)\end{tabular} & IS $\uparrow$ \\
    \midrule
    \multirow{5}{*}{GEAR-L} & \multirow{5}{*}{343M} & \begin{tabular}[c]{@{}c@{}}Fixed tokenizer\\(400K)\end{tabular} & PPVQ & 17.22 & 4.59 & 170 \\
    \cmidrule(lr){3-7}
     & & \multirow{2}{*}{\begin{tabular}[c]{@{}c@{}}Stage-1\\(400K)\end{tabular}} & IBQ & 18.6 & 4.91 & 167 \\
     & & & PPVQ & \textbf{13.1} & \textbf{4.03} & \textbf{191} \\
    \cmidrule(lr){3-7}
     & & \multirow{2}{*}{\begin{tabular}[c]{@{}c@{}}+ Stage-2\\(200K)\end{tabular}} & IBQ & 13.70 & 3.66 & 202 \\
     & & & PPVQ & \textbf{9.51} & \textbf{3.45} & \textbf{231} \\
    \midrule[1.2pt]
    \multirow{2}{*}{GEAR-B} & \multirow{2}{*}{111M} & \multirow{4}{*}{\begin{tabular}[c]{@{}c@{}}Stage-1\\(400K)\end{tabular}} & IBQ & 26.5 & 9.90 & 109 \\
     & & & PPVQ & \textbf{21.8} & \textbf{8.76} & \textbf{115} \\
    \cmidrule(lr){1-2}\cmidrule(lr){4-7}
    \multirow{2}{*}{GEAR-XL} & \multirow{2}{*}{775M} & & IBQ & 15.9 & 4.02 & 192 \\
     & & & PPVQ & \textbf{11.5} & \textbf{3.43} & \textbf{208} \\
    \bottomrule
  \end{tabular}}
\end{wraptable}

AR generators are usually trained on a frozen tokenizer, so the codebook is fixed before the generator is trained.
GEAR~\cite{gear} instead trains the VQ tokenizer and the AR generator together, with generator features aligned to a pretrained vision encoder.
In this setting, the generator loss moves the encoder at every step, so the codebook has to keep up with it.
We therefore expect the gain from sending the gradient to every code to be largest here.
We follow the official IBQ run of GEAR~\cite{gear} and replace only the assignment rule, with PPVQ-IBQ.
In stage 1, the tokenizer and the AR generator are trained together for 400K steps with batch size 256, and in stage 2 the generator alone is trained on the fixed tokenizer for another 200K steps.

At all three model sizes, PPVQ lowers stage-1 gFID without guidance by 18--30\% (\cref{tab:gear}), and for GEAR-L the gap remains after stage 2 (9.51 against 13.70).
Joint training also beats a fixed PPVQ tokenizer trained with the same generator budget (13.1 against 17.22).
We attribute this improvement to the gradient that every code receives, which lets the codebook keep up with the encoder as it moves.

\Needspace{8\baselineskip}
\section{Analysis and Ablation}
\label{sec:analysis}

\subsection{Codebook Geometry}
\label{sec:geometry}

We measure the codebook geometry of each trained codebook with two metrics.
(i) \emph{Effective usage} is the perplexity $\exp(-\sum_k f_k \log f_k)$ divided by the codebook size $K$, where $f_k$ is the frequency with which code $k$ is selected on the 50K ImageNet validation images.
It equals 1 only when all codes are selected equally often, so it measures how evenly the encoder features spread over the codes, whereas codebook usage in \cref{tab:recon} only counts the codes in use.
(ii) \emph{Spacing irregularity} is the coefficient of variation $\mathrm{std}(d_k)/\mathrm{mean}(d_k)$ of the distance $d_k$ from each code to its nearest neighbor.
It is 0 when all spacings are equal, as in the fixed grid of FSQ.

\Needspace{18\baselineskip}
\begin{wrapfigure}[18]{r}{0.5\textwidth}
  \centering
  \includegraphics[width=\linewidth]{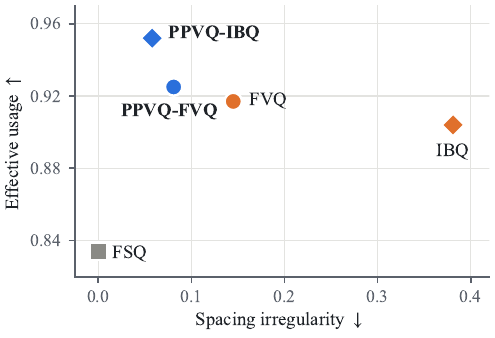}
  \caption{\textbf{Learned codebook geometry} with 16K codebook. Spacing irregularity (coefficient of variation of nearest-neighbor distances, lower is more even) against effective codebook usage (perplexity divided by $K$, higher is better).}
  \label{fig:geometry}
\end{wrapfigure}

\Cref{sec:pullpush} hypothesizes more balanced codebook utilization for PPVQ, and we also examine how evenly the codes are spaced.
PPVQ lowers spacing irregularity on both backbones, from 0.145 to 0.081 on FVQ and from 0.381 to 0.058 on IBQ (\cref{fig:geometry}).
Effective usage rises more where the baseline leaves codes unused.
FVQ already uses all of its codes, and its effective usage moves only from 0.917 to 0.925.
IBQ uses 95.5\% of its codes, and its effective usage rises from 0.904 to 0.952.
FSQ is evenly spaced but has the lowest effective usage (0.834), because a fixed grid cannot follow the density of encoder features, which adapts to the data distribution.
On both backbones, PPVQ thus learns a codebook that uses its codes most evenly and has more regular spacing than the baseline, without auxiliary losses.

\WFclear
\vspace{3.5\baselineskip}
\Needspace{18\baselineskip}
\subsection{Training without Auxiliary Losses}
\label{sec:noaux}

\begin{wrapfigure}{r}{0.48\textwidth}
  \centering
  \vspace{-4em}
  \includegraphics[width=\linewidth]{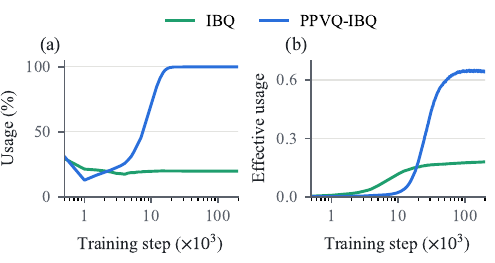}
  \caption{\textbf{Codebook usage without auxiliary losses.} IBQ and PPVQ-IBQ with 16K codes are trained with the codebook, commitment, and entropy losses set to zero. (a) Codebook usage and (b) effective codebook usage, measured every 500 steps on training images.}
  \label{fig:noaux}
  \vspace{-3em}
\end{wrapfigure}

We train IBQ with 16K codes after setting its codebook, commitment, and entropy losses to zero and compare it with PPVQ-IBQ under the same loss setting (\cref{fig:noaux}).
Both runs train for 200K steps at batch size 64 with the perceptual and adversarial losses of IBQ.

After the first 2K steps, only about 20\% of the codes remain in use in either run (\cref{fig:noaux}a).
IBQ does not recover and still uses 19.8\% of its codes at 100K steps, so it needs auxiliary losses to keep its codebook in use.
PPVQ-IBQ brings the unused codes back without auxiliary losses, uses almost all of them by 20K steps, and uses every code at 100K steps.

\subsection{Ablation Study}
\label{sec:ablation}

We change the kernel temperature $\tau$ of PPVQ-FVQ with 16K codes, with the other settings as in \cref{sec:experiments} (\cref{tab:ablation}).
The temperature sets the width of the posterior in the backward pass and does not change the assignment in the forward pass.
Increasing $\tau$ from 1 to 4 and 16 raises rFID from 1.269 to 1.328 and 1.917.
A large $\tau$ concentrates the posterior on the few nearest codes, so each encoder feature is pulled and pushed only by these codes instead of following the reconstruction gradient.
Encoder features then gather on the codes already in use, and 87\% of codes are unused at $\tau=16$.
Lowering $\tau$ to 0.5 gives a similar rFID (1.263).
In joint training, cutting the gradient to the unselected codes raises gFID from 14.1 to 16.3 (\cref{tab:cause}).

\begin{table}[!h]
  \centering
  \caption{\textbf{Effect of the kernel temperature $\tau$.} rFID of PPVQ-FVQ with 16K codes (default $\tau=1$).}
  \label{tab:ablation}
  \resizebox{0.36\linewidth}{!}{%
  \begin{tabular}{lcccc}
    \toprule
    Setting & $\tau=0.5$ & $\tau=1$ & $\tau=4$ & $\tau=16$ \\
    \midrule
    rFID $\downarrow$ & \textbf{1.263} & \underline{1.269} & 1.328 & 1.917 \\
    \bottomrule
  \end{tabular}}
\end{table}

\section{Related Work}
\label{sec:related}

\paragraph{Vector quantization for image reconstruction.}
VQ-VAE~\cite{van2017vqvae} trains the codebook with a codebook loss and the encoder with a commitment loss, using the straight-through estimator~\cite{bengio2013ste} to pass the decoder gradient to the encoder.
Many follow-up works address the low codebook utilization that appears as the codebook grows~\cite{yu2022vitvqgan,zhu2024vqganlc,huh2023straightening,fifty2025rotation,zheng2023cvq,zhang2023regvq,yu2024magvit2}.
IBQ~\cite{shi2025ibq} sends gradients to all codes through a softmax over dot products, as in Gumbel-softmax relaxations~\cite{jang2017gumbel,ramesh2021dalle}, and adds an entropy penalty.
SimVQ~\cite{zhu2024simvq} and FVQ~\cite{fvq} pass all codes through a shared projector, so the loss on the selected codes also moves the others.
However, most of these methods still rely on the auxiliary losses to train the codebook.
We instead remove them, since they are poorly aligned with the reconstruction gradient (\cref{sec:motivation}).

Other quantizers train the codes without auxiliary losses~\cite{takida2022sqvae,yan2024gmvq,vali2026diveq}.
FSQ~\cite{mentzer2024fsq} replaces the learned codebook with a fixed grid, so it needs no auxiliary losses.
However, a fixed grid cannot follow the density of the encoder features, so its codes are used unevenly.
We instead keep a learned codebook and adopt the soft-to-hard estimator~\cite{agustsson2017soft,mentzer2018conditional}, which uses hard assignment in the forward pass and a softmax over distances to the codes in the backward pass (\cref{sec:ppvq}).
We show through the pull-push gradient why a learned codebook then needs no per-code auxiliary loss.

\paragraph{Autoregressive (AR) image generation.}
AR generators~\cite{razavi2019vqvae2,esser2021vqgan,lee2022rqvae,sun2024llamagen,luo2024openmagvit2,tian2024var} and unified multimodal models~\cite{chen2025janus,emu35} generate images as discrete tokens from a VQ tokenizer.
These generators are usually trained on a frozen tokenizer, although several recent works propose end-to-end joint training of the tokenizer and the generator~\cite{leng2025repae,chu2026e2e,gear}.
GEAR~\cite{gear} aligns generator features with a pretrained vision encoder~\cite{yu2025repa} to train a VQ tokenizer and an AR generator jointly.
These works study the training recipe, whereas we study how the quantizer passes the gradient of the final loss to the codebook inside this recipe.

\section{Conclusion}
\label{sec:conclusion}

We propose PPVQ, which sends the reconstruction gradient to every code and trains the whole tokenizer with the reconstruction loss alone.
The gradient pulls a code toward an encoder feature when selecting that code would lower the loss and pushes it away otherwise.
We show that the codebook loss gradient is poorly aligned with the reconstruction gradient and that the commitment loss gradient opposes it for most encoder features, so these auxiliary losses can work against reconstruction.
On ImageNet $256\times256$, PPVQ improves the reconstruction quality of the FVQ and IBQ tokenizers and the generation quality of the AR models trained on its tokens, with every code in use.
We observe a larger improvement when the tokenizer and the generator are trained jointly.

\paragraph{Limitations.} Our experiments focus on tokenizers trained on ImageNet and on class-conditional AR generation.
We have not yet studied higher resolutions (e.g., $1024\times1024$), larger and more diverse training data, or text-conditional generation.
Since PPVQ changes only the backward pass of the quantizer and adds no loss term, we expect it to apply to these settings without modification and consider them promising directions for future work.

\setlength{\bibsep}{4pt}
\clearpage
\bibliographystyle{ieeenat_fullname}
\bibliography{main}

@inproceedings{van2017vqvae,
  author    = {van den Oord, Aaron and Vinyals, Oriol and Kavukcuoglu, Koray},
  title     = {Neural Discrete Representation Learning},
  booktitle = {Advances in Neural Information Processing Systems},
  year      = {2017}
}

@inproceedings{esser2021vqgan,
  author    = {Esser, Patrick and Rombach, Robin and Ommer, Bj{\"o}rn},
  title     = {Taming Transformers for High-Resolution Image Synthesis},
  booktitle = {Proceedings of the IEEE/CVF Conference on Computer Vision and Pattern Recognition (CVPR)},
  pages     = {12873--12883},
  year      = {2021}
}

@article{bengio2013ste,
  author  = {Bengio, Yoshua and L{\'e}onard, Nicholas and Courville, Aaron},
  title   = {Estimating or Propagating Gradients Through Stochastic Neurons for Conditional Computation},
  journal = {arXiv preprint arXiv:1308.3432},
  year    = {2013}
}

@inproceedings{yu2022vitvqgan,
  author    = {Yu, Jiahui and Li, Xin and Koh, Jing Yu and Zhang, Han and Pang, Ruoming and Qin, James and Ku, Alexander and Xu, Yuanzhong and Baldridge, Jason and Wu, Yonghui},
  title     = {Vector-quantized Image Modeling with Improved {VQGAN}},
  booktitle = {International Conference on Learning Representations},
  year      = {2022}
}

@inproceedings{yu2024magvit2,
  author    = {Yu, Lijun and Lezama, Jos{\'e} and Gundavarapu, Nitesh Bharadwaj and Versari, Luca and Sohn, Kihyuk and Minnen, David and Cheng, Yong and Gupta, Agrim and Gu, Xiuye and Hauptmann, Alexander G. and Gong, Boqing and Yang, Ming-Hsuan and Essa, Irfan and Ross, David and Jiang, Lu},
  title     = {Language Model Beats Diffusion -- Tokenizer is Key to Visual Generation},
  booktitle = {International Conference on Learning Representations},
  pages     = {765--783},
  year      = {2024}
}

@inproceedings{mentzer2024fsq,
  author    = {Mentzer, Fabian and Minnen, David and Agustsson, Eirikur and Tschannen, Michael},
  title     = {Finite Scalar Quantization: {VQ-VAE} Made Simple},
  booktitle = {International Conference on Learning Representations},
  pages     = {51772--51783},
  year      = {2024}
}

@inproceedings{zhu2024vqganlc,
  author    = {Zhu, Lei and Wei, Fangyun and Lu, Yanye and Chen, Dong},
  title     = {Scaling the Codebook Size of {VQ-GAN} to 100,000 with a Utilization Rate of 99\%},
  booktitle = {Advances in Neural Information Processing Systems},
  pages     = {12612--12635},
  year      = {2024}
}

@inproceedings{zhu2024simvq,
  author    = {Zhu, Yongxin and Li, Bocheng and Xin, Yifei and Xia, Zhihua and Xu, Linli},
  title     = {Addressing Representation Collapse in Vector Quantized Models with One Linear Layer},
  booktitle = {Proceedings of the IEEE/CVF International Conference on Computer Vision (ICCV)},
  pages     = {22968--22977},
  year      = {2025}
}

@inproceedings{fvq,
  author    = {Chang, Yifan and Qin, Jie and Qiao, Limeng and Wang, Xiaofeng and Zhu, Zheng and Ma, Lin and Wang, Xingang},
  title     = {Scalable Training for Vector-Quantized Networks with 100\% Codebook Utilization},
  booktitle = {International Conference on Learning Representations},
  pages     = {92236--92257},
  year      = {2026}
}

@inproceedings{shi2025ibq,
  author    = {Shi, Fengyuan and Luo, Zhuoyan and Ge, Yixiao and Yang, Yujiu and Shan, Ying and Wang, Limin},
  title     = {Scalable Image Tokenization with Index Backpropagation Quantization},
  booktitle = {Proceedings of the IEEE/CVF International Conference on Computer Vision (ICCV)},
  pages     = {16037--16046},
  year      = {2025}
}

@inproceedings{fifty2025rotation,
  author    = {Fifty, Christopher and Junkins, Ronald and Duan, Dennis and Iyengar, Aniketh and Liu, Jerry and Amid, Ehsan and Thrun, Sebastian and R{\'e}, Christopher},
  title     = {Restructuring Vector Quantization with the Rotation Trick},
  booktitle = {International Conference on Learning Representations},
  pages     = {19153--19188},
  year      = {2025}
}

@inproceedings{jang2017gumbel,
  author    = {Jang, Eric and Gu, Shixiang and Poole, Ben},
  title     = {Categorical Reparameterization with {Gumbel-Softmax}},
  booktitle = {International Conference on Learning Representations},
  year      = {2017}
}

@inproceedings{ramesh2021dalle,
  author    = {Ramesh, Aditya and Pavlov, Mikhail and Goh, Gabriel and Gray, Scott and Voss, Chelsea and Radford, Alec and Chen, Mark and Sutskever, Ilya},
  title     = {Zero-Shot Text-to-Image Generation},
  booktitle = {International Conference on Machine Learning},
  pages     = {8821--8831},
  year      = {2021}
}

@article{sun2024llamagen,
  author  = {Sun, Peize and Jiang, Yi and Chen, Shoufa and Zhang, Shilong and Peng, Bingyue and Luo, Ping and Yuan, Zehuan},
  title   = {Autoregressive Model Beats Diffusion: {Llama} for Scalable Image Generation},
  journal = {arXiv preprint arXiv:2406.06525},
  year    = {2024}
}

@inproceedings{tian2024var,
  author    = {Tian, Keyu and Jiang, Yi and Yuan, Zehuan and Peng, Bingyue and Wang, Liwei},
  title     = {Visual Autoregressive Modeling: Scalable Image Generation via Next-Scale Prediction},
  booktitle = {Advances in Neural Information Processing Systems},
  pages     = {84839--84865},
  year      = {2024}
}

@article{luo2024openmagvit2,
  author  = {Luo, Zhuoyan and Shi, Fengyuan and Ge, Yixiao and Yang, Yujiu and Wang, Limin and Shan, Ying},
  title   = {{Open-MAGVIT2}: An Open-Source Project Toward Democratizing Auto-regressive Visual Generation},
  journal = {arXiv preprint arXiv:2409.04410},
  year    = {2024}
}

@inproceedings{chang2022maskgit,
  author    = {Chang, Huiwen and Zhang, Han and Jiang, Lu and Liu, Ce and Freeman, William T.},
  title     = {{MaskGIT}: Masked Generative Image Transformer},
  booktitle = {Proceedings of the IEEE/CVF Conference on Computer Vision and Pattern Recognition (CVPR)},
  pages     = {11315--11325},
  year      = {2022}
}

@inproceedings{rombach2022ldm,
  author    = {Rombach, Robin and Blattmann, Andreas and Lorenz, Dominik and Esser, Patrick and Ommer, Bj{\"o}rn},
  title     = {High-Resolution Image Synthesis With Latent Diffusion Models},
  booktitle = {Proceedings of the IEEE/CVF Conference on Computer Vision and Pattern Recognition (CVPR)},
  pages     = {10684--10695},
  year      = {2022}
}

@inproceedings{dhariwal2021adm,
  author    = {Dhariwal, Prafulla and Nichol, Alexander},
  title     = {Diffusion Models Beat {GANs} on Image Synthesis},
  booktitle = {Advances in Neural Information Processing Systems},
  pages     = {8780--8794},
  year      = {2021}
}

@inproceedings{yu2025repa,
  author    = {Yu, Sihyun and Kwak, Sangkyung and Jang, Huiwon and Jeong, Jongheon and Huang, Jonathan and Shin, Jinwoo and Xie, Saining},
  title     = {Representation Alignment for Generation: Training Diffusion Transformers Is Easier Than You Think},
  booktitle = {International Conference on Learning Representations},
  pages     = {87400--87442},
  year      = {2025}
}

@article{gear,
  author  = {Lin, Bin and Liu, Zheyuan and Lin, Chenguo and Chen, Sixiang and Ge, Yunyang and Lin, Yunlong and Zhang, Jianwei and Yang, Miles and Zhong, Zhao and Bo, Liefeng and Yuan, Li},
  title   = {{GEAR}: Guided End-to-End AutoRegression for Image Synthesis},
  journal = {arXiv preprint arXiv:2606.32039},
  year    = {2026}
}

@inproceedings{chu2026e2e,
  author    = {Chu, Wenda and Zhang, Bingliang and Han, Jiaqi and Li, Yizhuo and Yang, Linjie and Yue, Yisong and Guo, Qiushan},
  title     = {End-to-End Autoregressive Image Generation with {1D} Semantic Tokenizer},
  booktitle = {International Conference on Machine Learning},
  pages     = {20707--20721},
  year      = {2026}
}

@article{chen2025janus,
  author  = {Chen, Xiaokang and Wu, Zhiyu and Liu, Xingchao and Pan, Zizheng and Liu, Wen and Xie, Zhenda and Yu, Xingkai and Ruan, Chong},
  title   = {{Janus-Pro}: Unified Multimodal Understanding and Generation with Data and Model Scaling},
  journal = {arXiv preprint arXiv:2501.17811},
  year    = {2025}
}

@article{emu35,
  author  = {Cui, Yufeng and Chen, Honghao and Deng, Haoge and Huang, Xu and Li, Xinghang and Liu, Jirong and Liu, Yang and Luo, Zhuoyan and Wang, Jinsheng and Wang, Wenxuan and Wang, Yueze and Wang, Chengyuan and Zhang, Fan and Zhao, Yingli and Pan, Ting and Li, Xianduo and Hao, Zecheng and Ma, Wenxuan and Chen, Zhuo and Ao, Yulong and Huang, Tiejun and Wang, Zhongyuan and Wang, Xinlong},
  title   = {{Emu3.5}: Native Multimodal Models are World Learners},
  journal = {arXiv preprint arXiv:2510.26583},
  year    = {2025}
}

@inproceedings{huh2023straightening,
  author    = {Huh, Minyoung and Cheung, Brian and Agrawal, Pulkit and Isola, Phillip},
  title     = {Straightening Out the Straight-Through Estimator: Overcoming Optimization Challenges in Vector Quantized Networks},
  booktitle = {International Conference on Machine Learning},
  pages     = {14096--14113},
  year      = {2023}
}

@inproceedings{agustsson2017soft,
  author    = {Agustsson, Eirikur and Mentzer, Fabian and Tschannen, Michael and Cavigelli, Lukas and Timofte, Radu and Benini, Luca and Van Gool, Luc},
  title     = {Soft-to-Hard Vector Quantization for End-to-End Learning Compressible Representations},
  booktitle = {Advances in Neural Information Processing Systems},
  year      = {2017}
}

@inproceedings{mentzer2018conditional,
  author    = {Mentzer, Fabian and Agustsson, Eirikur and Tschannen, Michael and Timofte, Radu and Van Gool, Luc},
  title     = {Conditional Probability Models for Deep Image Compression},
  booktitle = {Proceedings of the IEEE/CVF Conference on Computer Vision and Pattern Recognition (CVPR)},
  pages     = {4394--4402},
  year      = {2018}
}

@inproceedings{leng2025repae,
  author    = {Leng, Xingjian and Singh, Jaskirat and Hou, Yunzhong and Xing, Zhenchang and Xie, Saining and Zheng, Liang},
  title     = {{REPA-E}: Unlocking {VAE} for End-to-End Tuning of Latent Diffusion Transformers},
  booktitle = {Proceedings of the IEEE/CVF International Conference on Computer Vision (ICCV)},
  pages     = {18262--18272},
  year      = {2025}
}

@inproceedings{takida2022sqvae,
  author    = {Takida, Yuhta and Shibuya, Takashi and Liao, Weihsiang and Lai, Chieh-Hsin and Ohmura, Junki and Uesaka, Toshimitsu and Murata, Naoki and Takahashi, Shusuke and Kumakura, Toshiyuki and Mitsufuji, Yuki},
  title     = {{SQ-VAE}: Variational {B}ayes on Discrete Representation with Self-annealed Stochastic Quantization},
  booktitle = {International Conference on Machine Learning},
  pages     = {20987--21012},
  year      = {2022}
}

@article{yan2024gmvq,
  author  = {Yan, Mingyuan and Wu, Jiawei and Shah, Rushi and Liu, Dianbo},
  title   = {Gaussian Mixture Vector Quantization with Aggregated Categorical Posterior},
  journal = {arXiv preprint arXiv:2410.10180},
  year    = {2024}
}

@inproceedings{vali2026diveq,
  author    = {Vali, Mohammad Hassan and B{\"a}ckstr{\"o}m, Tom and Solin, Arno},
  title     = {{DiVeQ}: Differentiable Vector Quantization Using the Reparameterization Trick},
  booktitle = {International Conference on Learning Representations},
  pages     = {17839--17881},
  year      = {2026}
}

@inproceedings{zheng2023cvq,
  author    = {Zheng, Chuanxia and Vedaldi, Andrea},
  title     = {Online Clustered Codebook},
  booktitle = {Proceedings of the IEEE/CVF International Conference on Computer Vision (ICCV)},
  pages     = {22798--22807},
  year      = {2023}
}

@inproceedings{zhang2023regvq,
  author    = {Zhang, Jiahui and Zhan, Fangneng and Theobalt, Christian and Lu, Shijian},
  title     = {Regularized Vector Quantization for Tokenized Image Synthesis},
  booktitle = {Proceedings of the IEEE/CVF Conference on Computer Vision and Pattern Recognition (CVPR)},
  pages     = {18467--18476},
  year      = {2023}
}

@inproceedings{razavi2019vqvae2,
  author    = {Razavi, Ali and van den Oord, Aaron and Vinyals, Oriol},
  title     = {Generating Diverse High-Fidelity Images with {VQ-VAE-2}},
  booktitle = {Advances in Neural Information Processing Systems},
  year      = {2019}
}

@inproceedings{lee2022rqvae,
  author    = {Lee, Doyup and Kim, Chiheon and Kim, Saehoon and Cho, Minsu and Han, Wook-Shin},
  title     = {Autoregressive Image Generation Using Residual Quantization},
  booktitle = {Proceedings of the IEEE/CVF Conference on Computer Vision and Pattern Recognition (CVPR)},
  pages     = {11523--11532},
  year      = {2022}
}

@inproceedings{deng2009imagenet,
  author    = {Deng, Jia and Dong, Wei and Socher, Richard and
               Li, Li-Jia and Li, Kai and Li, Fei-Fei},
  title     = {{ImageNet}: A Large-Scale Hierarchical Image Database},
  booktitle = {2009 IEEE Conference on Computer Vision and Pattern Recognition},
  pages     = {248--255},
  year      = {2009},
  doi       = {10.1109/CVPR.2009.5206848}
}

@inproceedings{zhang2018lpips,
  author    = {Zhang, Richard and Isola, Phillip and Efros, Alexei A. and Shechtman, Eli and Wang, Oliver},
  title     = {The Unreasonable Effectiveness of Deep Features as a Perceptual Metric},
  booktitle = {Proceedings of the IEEE/CVF Conference on Computer Vision and Pattern Recognition (CVPR)},
  pages     = {586--595},
  year      = {2018}
}

@inproceedings{karras2018progressive,
  author    = {Karras, Tero and Aila, Timo and Laine, Samuli and Lehtinen, Jaakko},
  title     = {Progressive Growing of {GANs} for Improved Quality, Stability, and Variation},
  booktitle = {International Conference on Learning Representations},
  year      = {2018}
}

\clearpage
\appendix
\section*{Appendix}

\section{Proof of Proposition~\ref{prop1}}
\label{sec:supp_derivation}
\begingroup
\allowdisplaybreaks

We consider a single encoder feature $z_i$ and a codebook $\mathcal{C}=\{\mathcal{C}_k\}_{k=1}^K$.
Let $f(z_i, \mathcal{C}_k) = -\tfrac{\tau}{2}\lVert z_i - \mathcal{C}_k \rVert^2$.
We first derive the gradient of $\Lrec$ with respect to each code $\mathcal{C}_k$ in \cref{eq:prop1}.
\begin{align*}
&\frac{\partial \Lrec}{\partial \mathcal{C}_k}
= \frac{\partial \Lrec}{\partial z_{q, i}} \frac{\partial z_{q, i}}{\partial \mathcal{C}_k} + \sum_{j=1}^K
   \frac{\partial \Lrec}{\partial p_{i,j}}
   \frac{\partial p_{i,j}}{\partial \mathcal{C}_k} \\
&= r_{i, k} \frac{\partial \Lrec}{\partial z_{q, i}} + \sum_{j=1}^K
   \frac{\partial \Lrec}{\partial r_{i,j}}
   \frac{\partial p_{i,j}}{\partial \mathcal{C}_k} \qquad (\because \text{\cref{eq:ste}}) \\
&= r_{i, k} \frac{\partial \Lrec}{\partial z_{q, i}} + \frac{\partial \Lrec}{\partial r_{i,k}}
   \frac{\partial p_{i,k}}{\partial \mathcal{C}_k}
   + \sum_{\substack{j=1 \\ j\ne k}}^K \frac{\partial \Lrec}{\partial r_{i,j}}
     \frac{\partial p_{i,j}}{\partial \mathcal{C}_k} \\
&= r_{i, k} \frac{\partial \Lrec}{\partial z_{q, i}} + \frac{\partial \Lrec}{\partial r_{i,k}}
   p_{i,k}(1-p_{i,k})
   \frac{\partial}{\partial \mathcal{C}_k} f(z_i,\mathcal{C}_k) \\*
   & \quad - \sum_{\substack{j=1 \\ j\ne k}}^K
     \frac{\partial \Lrec}{\partial r_{i,j}}
     p_{i,j} p_{i,k}
     \frac{\partial}{\partial \mathcal{C}_k} f(z_i,\mathcal{C}_k) \\
&= r_{i, k} \frac{\partial \Lrec}{\partial z_{q, i}} + \\*
    & \quad \frac{\partial f(z_i,\mathcal{C}_k)}{\partial \mathcal{C}_k}
   \left\{
     \frac{\partial \Lrec}{\partial r_{i,k}}p_{i,k}(1-p_{i,k})
     - \sum_{\substack{j=1 \\ j\ne k}}^K \frac{\partial \Lrec}{\partial r_{i,j}}p_{i,j} p_{i,k}
   \right\} \\
&= r_{i, k} \frac{\partial \Lrec}{\partial z_{q, i}} + \\*
    & \quad \frac{\partial f(z_i,\mathcal{C}_k)}{\partial \mathcal{C}_k}
   \left\{
     \frac{\partial \Lrec}{\partial r_{i,k}}p_{i,k}
     - \frac{\partial \Lrec}{\partial r_{i,k}}p_{i,k}^2
     - p_{i,k}\sum_{\substack{j=1 \\ j\ne k}}^K \frac{\partial \Lrec}{\partial r_{i,j}}p_{i,j}
   \right\} \\
&= r_{i, k} \frac{\partial \Lrec}{\partial z_{q, i}} + \frac{\partial f(z_i,\mathcal{C}_k)}{\partial \mathcal{C}_k}
   \left(
     \frac{\partial \Lrec}{\partial r_{i,k}}p_{i,k}
     - p_{i,k}\sum_{j=1}^K \frac{\partial \Lrec}{\partial r_{i,j}}p_{i,j}
   \right) \\
&= \boxed{r_{i, k} \frac{\partial \Lrec}{\partial z_{q, i}} +
   \tau p_{i, k} \left(
     \frac{\partial \Lrec}{\partial r_{i,k}}
     - \sum_{j=1}^K \frac{\partial \Lrec}{\partial r_{i,j}}p_{i,j}
   \right)(z_i-\mathcal{C}_k)}.
\end{align*}

We next expand the gradient of $\Lrec$ with respect to the encoder feature $z_i$ in the same way.
\begin{align*}
\frac{\partial\Lrec}{\partial z_i}
&= \sum_{k=1}^K\frac{\partial\Lrec}{\partial p_{i,k}}
   \frac{\partial p_{i,k}}{\partial z_i} \\
&= \sum_{k=1}^K\frac{\partial\Lrec}{\partial r_{i,k}}
   \frac{\partial p_{i,k}}{\partial z_i} \qquad (\because \text{\cref{eq:ste}})\\
&= \sum_{k=1}^K\frac{\partial\Lrec}{\partial r_{i,k}}p_{i,k}
   \sum_{j=1}^K p_{i,j}\frac{\partial}{\partial z_i}
   \left(f(z_i,\mathcal{C}_k)-f(z_i,\mathcal{C}_j)\right) \\
&= \sum_{k=1}^K\frac{\partial\Lrec}{\partial r_{i,k}} p_{i,k}
   \sum_{j=1}^K p_{i,j}\tau(\mathcal{C}_k-\mathcal{C}_j) \\
&= \tau\sum_{k=1}^K\frac{\partial\Lrec}{\partial r_{i,k}}p_{i,k}
   \left(\mathcal{C}_k-\sum_{j=1}^K p_{i,j} \mathcal{C}_j\right) \\
&= \tau \left(\sum_{k=1}^K\frac{\partial\Lrec}{\partial r_{i,k}} p_{i,k} \mathcal{C}_k - \sum_{k=1}^K\frac{\partial\Lrec}{\partial r_{i,k}}p_{i,k} \sum_{j=1}^K p_{i,j} \mathcal{C}_j\right).
\end{align*}

Summing the code gradients over $k$ relates the two gradients.
\begin{align*}
&\sum_{k=1}^K\frac{\partial\Lrec}{\partial \mathcal{C}_k} \\*
&= \frac{\partial \Lrec}{\partial z_{q, i}} +
\sum_{k=1}^K \left(
   \tau p_{i, k} \left(
     \frac{\partial \Lrec}{\partial r_{i,k}}
     - \sum_{j=1}^K \frac{\partial \Lrec}{\partial r_{i,j}}p_{i,j}
   \right)(z_i-\mathcal{C}_k)\right) \\
&= \frac{\partial \Lrec}{\partial z_{q, i}} + \tau \sum_{k=1}^K\left(
   \frac{\partial\Lrec}{\partial r_{i,k}} p_{i,k}
   -p_{i,k}\sum_{j=1}^K\frac{\partial\Lrec}{\partial r_{i,j}} p_{i,j}
   \right)(z_i-\mathcal{C}_k) \\
&= \frac{\partial \Lrec}{\partial z_{q, i}} + \tau z_i\sum_{k=1}^K\left(
   \frac{\partial\Lrec}{\partial r_{i,k}} p_{i,k}
   -p_{i,k}\sum_{j=1}^K\frac{\partial\Lrec}{\partial r_{i,j}}p_{i,j}
   \right) \\*
&\quad -\tau\sum_{k=1}^K\left(
   \frac{\partial\Lrec}{\partial r_{i,k}}p_{i,k}
   -p_{i,k}\sum_{j=1}^K\frac{\partial\Lrec}{\partial r_{i,j}}p_{i,j}
   \right)\mathcal{C}_k \\
&= \frac{\partial \Lrec}{\partial z_{q, i}} + \tau z_i \left\{
   \sum_{k=1}^K\frac{\partial\Lrec}{\partial r_{i,k}}p_{i,k}
   -\underbrace{\left(\sum_{k=1}^K p_{i,k}\right)}_{=1}
    \sum_{j=1}^K\frac{\partial\Lrec}{\partial r_{i,j}}p_{i,j}
   \right\} \\*
&\quad -\tau\sum_{k=1}^K\left(
   \frac{\partial\Lrec}{\partial r_{i,k}} p_{i,k}
   -p_{i,k}\sum_{j=1}^K\frac{\partial\Lrec}{\partial r_{i,j}}p_{i,j}
   \right)\mathcal{C}_k \\
&= \frac{\partial \Lrec}{\partial z_{q, i}} - \tau\sum_{k=1}^K\left(
   \frac{\partial\Lrec}{\partial r_{i,k}} p_{i,k}
   -p_{i,k}\sum_{j=1}^K\frac{\partial\Lrec}{\partial r_{i,j}}p_{i,j}
   \right)\mathcal{C}_k \\
&= \frac{\partial \Lrec}{\partial z_{q, i}} - \tau \left(\sum_{k=1}^K\frac{\partial\Lrec}{\partial r_{i,k}} p_{i, k} \mathcal{C}_k
   -\sum_{j=1}^K\frac{\partial\Lrec}{\partial r_{i,j}}p_{i,j}\sum_{k=1}^K p_{i,k} \mathcal{C}_k\right) \\
&= \frac{\partial \Lrec}{\partial z_{q, i}} - \frac{\partial\Lrec}{\partial z_i}
\end{align*}

The last equality uses the expression for $\partial\Lrec/\partial z_i$ derived above.
Rearranging this relation and substituting the code gradient gives the encoder gradient in Proposition~\ref{prop1}.
\begin{align*}
\frac{\partial\Lrec}{\partial z_i} &= \frac{\partial \Lrec}{\partial z_{q, i}} - \sum_{k=1}^K\frac{\partial\Lrec}{\partial \mathcal{C}_k} \\
&= -\sum_{k=1}^K \left(
\tau p_{i, k} \left(
 \frac{\partial \Lrec}{\partial r_{i,k}}
 - \sum_{j=1}^K \frac{\partial \Lrec}{\partial r_{i,j}}p_{i,j}
    \right)(z_i-\mathcal{C}_k)\right) \\
&= \boxed{-\tau \sum_{k=1}^K p_{i, k} s_{i, k} (z_i-\mathcal{C}_k)},
\end{align*}
with $s_{i,k}$ as defined in Proposition~\ref{prop1}.
\endgroup

\section{Training details}
\label{sec:supp_details}

\paragraph{Datasets.}
We train all tokenizers, AR models, and joint-training runs on the ImageNet-1K training set~\cite{deng2009imagenet}, which has 1.28M images in 1{,}000 classes, at $256\times256$.
We use the 50K validation images only for evaluation.
CelebA-HQ~\cite{karras2018progressive} has 30K face images, and we use it only for evaluation.

\paragraph{PPVQ-FVQ.}
We follow the official implementation and training settings of FVQ~\cite{fvq}.
We train for 40 epochs with a global batch size of 128, a peak learning rate of $5\times10^{-4}$, and $\tau=1$.
The learning rate warms up over the first 4 epochs and then decays to 1\% of its peak value.
The optimizer is Adam with $\beta_1=0.9$ and $\beta_2=0.95$.
PPVQ-FVQ removes the codebook and commitment losses of FVQ and L2-normalizes the encoder features and the codes.
The codebook projector is QBridge-L/4 for 16K codes and QBridge-L/8 for 262K codes.

\paragraph{PPVQ-IBQ.}
We follow the official implementation and training settings of IBQ~\cite{shi2025ibq}.
We train for 330 epochs with a global batch size of 256 and a learning rate of $10^{-4}$, which decays in steps to 1\% of its initial value.
The optimizer is Adam with $\beta_1=0.5$ and $\beta_2=0.9$.
PPVQ-IBQ removes the codebook, commitment, and entropy losses of IBQ.

\paragraph{AR models.}
FVQ-L uses the LlamaGen-L architecture~\cite{sun2024llamagen} (343M parameters), and IBQ-L uses the architecture of the same name in IBQ~\cite{shi2025ibq} (649M parameters).
We train FVQ-L on PPVQ-FVQ tokens for 300 epochs with a global batch size of 1024 and IBQ-L on PPVQ-IBQ tokens for 350 epochs with a global batch size of 768.
Both models use AdamW with $\beta_1=0.9$, $\beta_2=0.95$, and a weight decay of 0.05.
The other training settings follow the official implementation of each model.
Both models sample with temperature 1.0, without top-$k$ or top-$p$ truncation, and with a constant CFG scale of 1.5.

\paragraph{Joint training.}
We follow the official implementation and training settings of GEAR~\cite{gear} with DINOv2 ViT-B/14 as the vision encoder and replace its IBQ quantizer with PPVQ-IBQ, which removes the codebook and commitment losses.
The PPVQ-IBQ tokenizer is first trained alone for 50K steps.
Stage 1 then trains the tokenizer and the AR generator for 400K steps with a global batch size of 256, and stage 2 trains the generator on the fixed tokenizer for 200K steps.
We set the softmax temperature of GEAR's soft quantization to 0.05, because the cosine logits of PPVQ-IBQ are bounded and give a nearly uniform softmax at temperature 1.
We set the EMA decay to 0.999.
In joint training, the generator and alignment losses also update the encoder, and the assignments can concentrate on a few codes under these updates.
We therefore keep the entropy term of GEAR on the assignment distribution.

\paragraph{Evaluation.}
We compute rFID and codebook usage on the 50K ImageNet validation images at $256\times256$.
For generation, we sample 50K images and compute gFID, sFID, Inception Score, precision, and recall with the ADM evaluator against its ImageNet reference batch.
For CelebA-HQ, we use 5{,}000 images at $256\times256$ and compute rFID against the same images.

\paragraph{FSQ.}
We implement FSQ on the VQGAN backbone of the SimVQ codebase~\cite{zhu2024simvq} and follow the training settings of this codebase.
The FSQ tokenizers in \cref{tab:recon} use levels $(8,8,8,6,5)$ and $(8,8,8,8,8,8)$ and are trained for 50 epochs with a batch size of 256.

\paragraph{Compute.}
We train the tokenizers and the AR models on 8 or 16 NVIDIA H100 GPUs and each joint-training run on 8.

\section{Measuring code updates}
\label{sec:supp_q1}

\begin{table}[t]
  \centering
  \caption{\textbf{Auxiliary loss gradients against the reconstruction gradient.} Mean cosine similarity of the codebook loss gradient with $G_k^{\mathrm{rec}}$ and of the commitment gradient with $g_i^{\mathrm{rec}}$, and the share of codes or encoder features with negative cosine similarity (\cref{fig:q1_dir}). The last two columns are $R_{\mathrm{codebook}}$ and $R_{\mathrm{encoder}}$ in \cref{fig:q1_loss}.}
  \label{tab:supp_q1}
  \resizebox{0.9\linewidth}{!}{%
  \begin{tabular}{lcccccc}
    \toprule
    & \multicolumn{2}{c}{Codebook loss vs.\ $G_k^{\mathrm{rec}}$} & \multicolumn{2}{c}{Commitment vs.\ $g_i^{\mathrm{rec}}$} & \multicolumn{2}{c}{Images with higher $\Lrec$} \\
    \cmidrule(lr){2-3}\cmidrule(lr){4-5}\cmidrule(lr){6-7}
    Quantizer & Cosine & Codes with cos $<0$ & Cosine & Encoder features with cos $<0$ & $R_{\mathrm{codebook}}$ & $R_{\mathrm{encoder}}$ \\
    \midrule
    VQ & $+0.14$ & 33\% & $-0.25$ & 76\% & 64.8\% & 84.0\% \\
    FVQ & $+0.16$ & 31\% & $-0.21$ & 75\% & 94.9\% & 71.1\% \\
    IBQ & $+0.08$ & 35\% & $-0.19$ & 79\% & 93.2\% & 78.3\% \\
    \bottomrule
  \end{tabular}}
\end{table}

\paragraph{Direction of each auxiliary loss.}
\Cref{sec:obs_direction} defines $G_k^{\mathrm{rec}}$, the reconstruction gradient of code $\mathcal{C}_k$, in \cref{eq:q1_ref}.
The decoder takes the selected codes as its input, so $G_k^{\mathrm{rec}}$ is the gradient that $\mathcal{C}_k$ should receive from the reconstruction loss.
The straight-through estimator passes this gradient only to the encoder features.
$\Lrec$ is the reconstruction loss that each model uses in training.
We measure each model at checkpoints taken at 25\%, 50\%, 75\%, and 100\% of its training.
\Cref{tab:supp_q1} lists the values in \cref{fig:q1_dir,fig:q1_loss}.

\paragraph{Statistical tests.}
We test the two findings of \cref{sec:obs_direction} on the same checkpoints and images.
For the codebook loss, we resample the codes 2{,}000 times and take the 90\% bootstrap confidence interval of the mean cosine similarity.
The interval is $[0.137, 0.145]$ for VQ, $[0.156, 0.165]$ for FVQ, and $[0.076, 0.082]$ for IBQ.
All three intervals lie between 0.07 and 0.17, so the mean cosine similarity stays close to zero for every model.
For the commitment loss, encoder features of the same image are correlated, so we use a sign test over images.
The mean cosine similarity of an image is negative on nearly all images for every model, which gives $p<0.001$ in a one-sided sign test.

\Needspace{15\baselineskip}
\begin{wrapfigure}{r}{0.48\textwidth}
  \centering
  \vspace{-2em}
  \includegraphics[width=\linewidth]{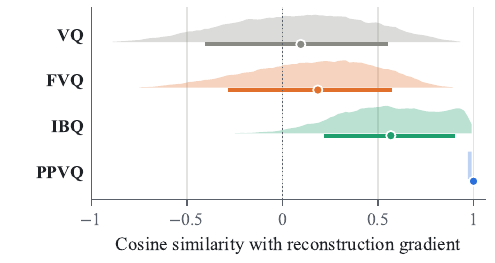}
  \caption{\textbf{Total code update and the reconstruction gradient.} Cosine similarity between the total update that each code receives and $G_k^{\mathrm{rec}}$ in \cref{eq:q1_ref}. The dot is the median and the bar spans the 10th to 90th percentiles.}
  \label{fig:supp_q1b}
  \vspace{-2em}
\end{wrapfigure}

\begin{figure}[!h]
  \centering
  \includegraphics[width=0.72\linewidth]{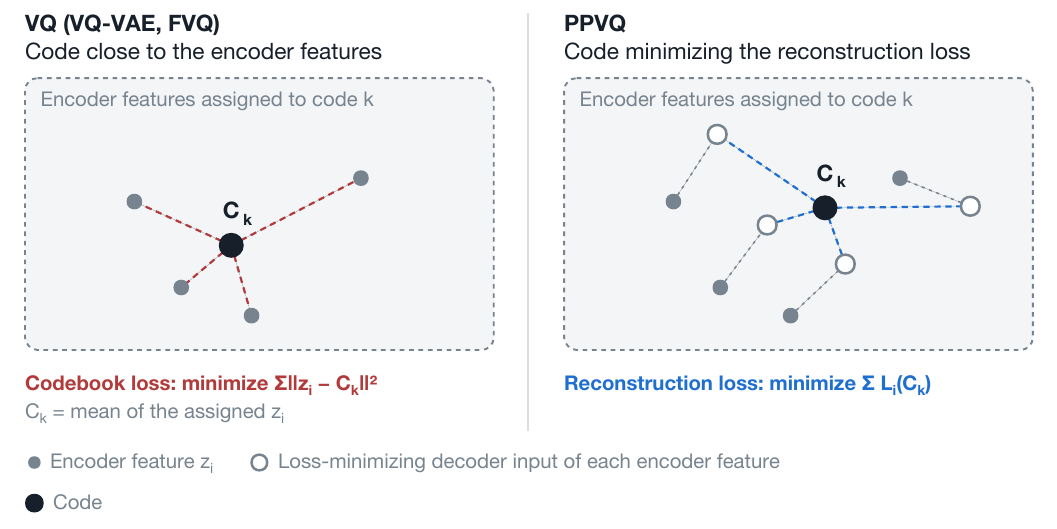}
  \caption{\textbf{Code updates of VQ and PPVQ.} Left: the codebook loss of VQ moves code $\mathcal{C}_k$ toward the mean of its assigned encoder features. Right: PPVQ moves $\mathcal{C}_k$ to lower the summed reconstruction loss of its assigned encoder features. Open circles mark the decoder input that minimizes the reconstruction loss of each encoder feature.}
  \label{fig:codes}
\end{figure}

\paragraph{Total code update.}
We also compare the total update that each code receives in training, which sums all training losses with their weights, with $G_k^{\mathrm{rec}}$ (\cref{fig:supp_q1b}).
The median cosine similarity is 0.10 for VQ, 0.18 for FVQ, and 0.57 for IBQ.
IBQ is the closest because it receives part of the reconstruction gradient through its softmax, but its codebook and entropy losses are added to that gradient.
PPVQ has no auxiliary loss, so each code is updated by the gradient of the reconstruction loss alone. This update has cosine similarity 0.999 with $G_k^{\mathrm{rec}}$ and the same norm.
\Cref{fig:codes} illustrates this difference.
The codebook loss of VQ moves each code toward the \emph{mean of its assigned encoder features}.
PPVQ moves each code in the direction that \emph{lowers the reconstruction loss of these encoder features}.

\paragraph{Change in reconstruction loss.}
For $R_{\mathrm{codebook}}$ (\cref{eq:r_code}), we convert the gradient of the codebook auxiliary losses into the update that the optimizer applies in training.
Every encoder feature keeps its code, and we measure the training reconstruction loss on the same images.
With the same step size $\lambda$, an update along $-G^{\mathrm{rec}}$ lowers the reconstruction loss on 94--99\% of the images (\cref{sec:obs_loss}).
In contrast, random directions with the same step size raise it on 55--59\% of the images.
For $R_{\mathrm{encoder}}$ (\cref{eq:r_enc}), we move each encoder feature by a step of size $\lambda$ along each of the two update directions and reassign the moved encoder features to their nearest codes.

\Needspace{16\baselineskip}
\section{Additional results}
\label{sec:supp_results}

\begin{wrapfigure}{r}{0.48\textwidth}
  \centering
  \vspace{-5em}
  \includegraphics[width=\linewidth]{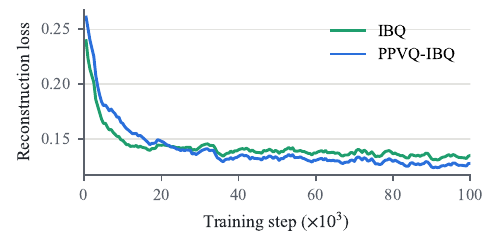}
  \caption{\textbf{Reconstruction loss without auxiliary losses.} Training reconstruction loss of the runs in \cref{fig:noaux} for the first 100K steps, averaged over 2.5K steps.}
  \label{fig:supp_noaux_rec}
  \vspace{-3em}
\end{wrapfigure}

\paragraph{Training without auxiliary losses.}
\Cref{fig:supp_noaux_rec} shows the training reconstruction loss of the two runs in \cref{sec:noaux}.
The loss of IBQ falls faster in the first 20K steps and decreases slowly afterwards.
After about 20K steps, the loss of PPVQ-IBQ is lower than that of IBQ and remains lower.
At 100K steps, it is 0.128 for PPVQ-IBQ and 0.135 for IBQ.
We attribute this difference to the codebook usage in \cref{fig:noaux}.
IBQ uses about 20\% of its codes, whereas PPVQ-IBQ brings the unused codes back and uses almost all of them by 20K steps.

\paragraph{Gradient to unselected codes in joint training.}
We test whether moving the unselected codes matters in joint training.
PPVQ-IBQ passes the reconstruction gradient to every code through the assignment probabilities (Proposition~\ref{prop1}).
We train a variant of PPVQ-IBQ in which only the selected code receives this gradient, while the encoder is trained as in PPVQ-IBQ.
Both runs start from the same PPVQ-IBQ tokenizer and train GEAR-L stage 1 for 150K steps with the settings in \cref{sec:supp_details}.
Cutting the gradient to the unselected codes raises gFID without guidance from 14.1 to 16.3 (\cref{tab:cause}).
An unselected code receives no gradient in the variant, so it is neither pulled toward nor pushed away from the encoder features.
The gradient to the unselected codes therefore accounts for part of the generation quality of PPVQ-IBQ in joint training.
The variant still reaches a lower gFID at 150K steps than IBQ at 400K steps (18.6).

\begin{table}[!h]
  \centering
  \caption{\textbf{Gradient to unselected codes in joint training.} GEAR-L stage 1, gFID without guidance. The variant starts from the same PPVQ-IBQ tokenizer. The IBQ row is the stage-1 result in \cref{tab:gear}.}
  \label{tab:cause}
  \resizebox{0.55\linewidth}{!}{%
  \begin{tabular}{lcc}
    \toprule
    Variant & Training steps & gFID $\downarrow$ \\
    \midrule
    IBQ & 400K & 18.6 \\
    PPVQ-IBQ, selected-code gradient only & 150K & 16.3 \\
    PPVQ-IBQ & 150K & 14.1 \\
    \bottomrule
  \end{tabular}}
\end{table}

\Needspace{12\baselineskip}
\section{Additional codebook geometry}
\label{sec:supp_geometry}

\begin{wraptable}{r}{0.60\textwidth}
  \centering
  \vspace{-1em}
  \caption{\textbf{Codebook geometry} with 16K codes (FSQ uses 15,360 codes on the FVQ backbone).}
  \label{tab:geometry}
  \resizebox{1.0\linewidth}{!}{%
  \begin{tabular}{lccccc}
    \toprule
    & FSQ & FVQ & PPVQ-FVQ & IBQ & PPVQ-IBQ \\
    \midrule
    Spacing irregularity $\downarrow$ & 0 & 0.145 & 0.081 & 0.381 & 0.058 \\
    Effective usage $\uparrow$ & 0.834 & 0.917 & 0.925 & 0.904 & 0.952 \\
    Usage $\uparrow$ & 100\% & 100\% & 100\% & 95.5\% & 100\% \\
    \bottomrule
  \end{tabular}}
\end{wraptable}

\Cref{tab:geometry} lists the values plotted in \cref{fig:geometry}, together with codebook usage.
Both metrics are defined in \cref{sec:geometry}.
For spacing irregularity, we measure the distance from each code to its nearest neighbor among all $K$ codes.
We measure it in the space where each quantizer assigns encoder features.
The distance is Euclidean for FSQ, FVQ, and IBQ, and it is the angle between two codes for PPVQ, whose codes lie on the unit sphere.
FSQ places its codes on a fixed grid, so all nearest-neighbor distances are equal and its spacing irregularity is 0.
For effective usage, we count how often each code is selected on the ImageNet validation images and divide the perplexity of these frequencies by $K$.
Usage is the share of codes that are selected at least once.

\end{document}